\documentclass[letterpaper,journal]{IEEEtran}

\usepackage{cite}
\usepackage{amsmath,amssymb,amsfonts}
\usepackage[T1]{fontenc}
\usepackage{graphicx}
\usepackage{textcomp}
\usepackage{xcolor}
\usepackage{booktabs}
\usepackage{multirow}
\usepackage{array}
\usepackage{url}
\usepackage{placeins}
\usepackage{dblfloatfix}

\usepackage{hyperref}
\hypersetup{
  pdfstartview={FitH},
  colorlinks=true,
  linkcolor=blue,
  citecolor=blue,
  urlcolor=blue,
}


\definecolor{rankgreen}{RGB}{0,128,0}

\newcommand{\method}{CWC-Fusion}
\newcommand{\best}[1]{\textbf{#1}}

\begin{document}

\title{Robust Lithology Identification Across Unseen Wells and Missing Log Curves via
Missingness-Explicit Dual-View Fusion}

\author{Yixin Wu$^{1}$, Haipeng Li$^{2,*}$, and Jin Ning$^{1}$%
\thanks{$^{1}$Yixin Wu, Jin Ning, Guo Zhang, and Bin Duo are with the College
of Computer Science and Cyber Security (Pilot Software College), Chengdu
University of Technology, Chengdu 610059, China.}%
\thanks{$^{2}$Haipeng Li is with the Institute of Sedimentary Geology,
Chengdu University of Technology, Chengdu 610059, China.}%
\thanks{This work was supported by the National Natural Science Foundation of China under
Grant No.~XXXX.}%
\thanks{$^{*}$Corresponding author: Haipeng Li.}}

\markboth{Submitted to IEEE Transactions on Geoscience and Remote Sensing}%
{Submitted to IEEE Transactions on Geoscience and Remote Sensing}

\maketitle

\begin{abstract}
Well-log lithology identification is scored by an asymmetric penalty matrix, must answer every
depth of a requested interval, and is routinely trained on curves that are partly absent. We show
that a widespread preprocessing step, unbounded within-well interpolation, silently fabricates
these absent curves: on the FORCE~2020 benchmark it writes synthetic neutron and density values
onto 33\% and 17\% of labeled test rows and onto 53\% of labeled rows of spatially isolated wells,
almost all as constant copies of an edge reading. We propose CWC-Fusion, a lithology
identification system built on four elements. A missingness-explicit representation interpolates
only gaps of at most ten samples, keeps longer gaps missing, and replaces them with a learned token
under curve-level dropout. An interval-aware dual view treats the interpreted interval as an input
and blends a full-well model, which adds interval-normalized channels to whole-well context, with
an interval-cropped model. A confidence-weighted, penalty-soft-label objective aligns training with
the scoring matrix. Gradient-boosted trees are fused in the log domain, and a single temperature
calibrates the output. Every weight is selected on validation wells. Under a well-isolated split of
118 wells, CWC-Fusion reaches a penalty of $-0.469$ on interpolation wells and $-0.315$ on
extrapolation wells. It outperforms ten published model families in all 20 comparisons on the rows
they all answer, every paired well-bootstrap interval excluding zero. When every labeled row must
be answered, whatever curves were logged, it is best in eight of nine metrics on interpolation wells
and seven on extrapolation wells against all of them, including eight families retrained on every
row (accuracy $0.818$ and $0.857$ against at most $0.747$ and $0.764$). Controlled ablations, including
eight imputation and mask designs and a test of prototype attention that led to its removal,
delimit the method space.
Code is available at \url{https://github.com/applex250/dxp01}.
\end{abstract}


\section{Introduction}

Well logs map a vector of physical measurements at every sampled depth to geological rock
classes, and this mapping underpins reservoir characterization, stratigraphic correlation,
and geomodel construction. Machine learning approaches to this task have evolved from early
neural networks and support vector machines~\cite{maiti2007nn,saraswat2015svm} to recurrent,
convolutional, and attention-based architectures that exploit the sequential structure of
logging runs~\cite{lstm2021lgrs,rnn2022lgrs,cnn2023lgrs,zhang2025csc,reformer2025lgrs}.
The FORCE~2020 machine learning competition made the task publicly measurable on Norwegian
offshore wells with twelve lithology classes and a fixed scoring rule~\cite{force2020}: the score
is the negative mean of a $12\times12$ penalty matrix $A$ whose entries span an order of
magnitude, so confusing Coal with Tuff costs little whereas confusing Basement with Shale is
severe. A deployed system must therefore align its objective and decision rule with $A$, answer
every depth of the interval it is asked to interpret, and do so when some curves were never
logged.

Three issues in current practice deserve attention.

\begin{itemize}
  \item \textbf{1)} \emph{Absent curves are filled before any model sees them.} Common
  pipelines interpolate each curve linearly within a well with no limit on gap length and copy the
  first and last readings outward. On FORCE~2020 this step writes synthetic neutron porosity
  (NPHI) onto 33\% of labeled test rows and synthetic density (RHOB) and NPHI onto 53\% of labeled
  rows of the extrapolation wells; 87--100\% of these values are constant edge copies and fewer than
  0.2\% come from short gaps (Section~\ref{sec:audit}). Models then learn from, and are scored on,
  fabricated measurements, and a missing-value sentinel for the tree learner almost never fires
  on the core curves.
  \item \textbf{2)} \emph{The interpreted interval is implicit.} Lithology labels cover only part
  of each well; 93--98\% of unlabeled rows lie above the first or below the last label, in top-hole
  sections where density and neutron logs are largely absent. Per-well normalization computed
  over the whole well therefore mixes the interval to be interpreted with sections nobody
  interprets, whereas a deployed request names the interval. Petrophysical practice normalizes
  logs within stratigraphic zones~\cite{shier2004}, but how a learned model should use the
  interpreted interval without losing whole-well context has not been studied.
  \item \textbf{3)} \emph{Training and decoding ignore the metric and the label quality.}
  Cross-entropy and argmax decoding treat every confusion equally, while the score is an
  asymmetric penalty expectation~\cite{elkan2001}; and the organizers ship a per-row interpreter
  confidence grade that existing pipelines discard, although label noise in this domain is a
  documented attribute rather than hidden structure~\cite{frenay2014}.
\end{itemize}

Evaluation compounds these issues: benchmark studies shuffle depth rows into folds so that a well
appears on both sides of a split, which overstates unseen-well performance~\cite{yue2026validation}, and comparisons rarely state who must answer the rows where a
model's required curves are absent.

To address them we propose CWC-Fusion (\underline{C}onfidence-\underline{W}eighted
\underline{C}apability \underline{F}usion), a lithology identification system whose design layers
answer these issues and whose every weight is selected on validation wells. The main
contributions are as follows.

\begin{enumerate}
  \item \emph{An imputation audit and a missingness-explicit representation.} We audit the legacy imputation, restrict
  interpolation to gaps of at most ten samples ($\approx1.5$\,m), leave longer gaps missing, mark
  availability with a mask, replace missing positions with a learned per-curve token, and train
  with curve-level dropout. Among eight imputation and mask designs this is the one selected on
  validation and uses no fabricated input.
  \item \emph{An interval-aware dual view.} Treating the interpreted interval as an input, a
  full-well model keeps whole-well context and adds channels normalized with interval statistics,
  an interval model is trained on the cropped interval, and the two are blended in the log domain
  with a validation-selected weight and calibrated by a single temperature.
  \item \emph{A confidence-weighted, penalty-aligned objective with capability-division fusion.}
  The interpreter confidence grade becomes a sample weight, and a soft target
  $\mathrm{softmax}(-A[y]/\tau)$, the soft ordinal encoding~\cite{diaz2019sord} with the
  scoring matrix as class distance, aligns training with the task's penalty; and log-domain
  fusion with gradient-boosted trees combines pointwise and sequence evidence; disagreement among
  seeded backbones routes the most expensive rows to review without labels.
  \item \emph{Missing-row evaluation protocols.} Under a well-isolated
  split~\cite{liu2026gaid,yue2026validation} with
  validation-only selection and well-clustered paired bootstrapping, we retrain ten published
  model families, compare them on nine metrics under complete-row, all-row (every labeled row
  answered, whatever curves were logged), and missing-row-retrained protocols,
  and report the controlled negative results that bound the design, including a direct test of
  whether learned prototype templates help.
\end{enumerate}

The rest of this paper is organized as follows. Section~\ref{sec:related} reviews related
work. Section~\ref{sec:method} introduces the method. Section~\ref{sec:experiments} evaluates it,
and Section~\ref{sec:conclusion} concludes the paper.

\section{Related Work}
\label{sec:related}

\subsection{Well-Log Lithology Identification}
\label{sec:related-wll}
Early work framed lithology identification as per-depth classification. Neural networks were
applied to individual log suites~\cite{maiti2007nn}, and kernel methods such as multiclass SVMs
and relevance vector machines long remained competitive on single-well
studies~\cite{saraswat2015svm,liu2020rv}. The FORCE~2020 competition shifted the setting to a
large multi-well benchmark scored by an asymmetric penalty matrix~\cite{force2020}, where
Random Forests and gradient-boosted trees over engineered features performed
strongly~\cite{breiman2001,chen2016xgb}. Subsequent deep models targeted the sequential nature of
logs: recurrent networks~\cite{hochreiter1997,cho2014,lstm2021lgrs,rnn2022lgrs}, convolutional
families~\cite{cnn2023lgrs,drsn2024lgrs}, graph-based feature extraction~\cite{graph2024lgrs},
active semi-supervised schemes~\cite{semisup2021gji}, and Transformer variants such as
ReFormer~\cite{reformer2025lgrs}, meta-learning adaptations~\cite{sun2026meta}, and
AdaBoost-Transformer~\cite{adabt2024lgrs}. Recent systems add structural or physical priors,
including spatially coupled prediction~\cite{zhang2021coupled}, robust unilateral
alignment~\cite{wu2022unilateral}, quantum-enhanced training~\cite{liu2022quantum}, stratigraphic
continuity~\cite{slictf2026}, multi-scale geological constraints under class
imbalance~\cite{gcmst2026}, category-wise sequence correlation filters~\cite{zhang2025csc}, and
microfacies models that tolerate variable log inputs~\cite{dong2026microfacies}. Most report
accuracy under shuffled or well-mixed splits, although whole-well holdouts with a spatial
audit~\cite{liu2026gaid} and a measured gap between row-level and leave-one-well-out macro-F1
(about 0.9 against 0.3--0.45)~\cite{yue2026validation} show what such splits overstate.

A concurrent work, GeoHier-RiskNet~\cite{pang2026geohier}, also targets FORCE~2020 with a penalty
matrix in the objective, out-of-fold tree priors combined with a sequence network, and
quality-aware encoding of missing or abnormal curves. It does not report the use of the
interpreter-confidence column, an audit of what the preprocessing writes into absent curves, the
treatment of the interpreted interval, or a well-isolated evaluation with well-clustered intervals,
which are the questions this paper isolates. Chen et al.~\cite{chen2026bdcc} also model incompleteness
explicitly on FORCE~2020, weighting samples by per-well missing rates rather than by the
confidence grade.

\subsection{Missing Measurements and Synthetic Logs}
\label{sec:related-missing}
Missing curves are the rule in multi-well data. Petrophysical practice predicts an absent log
from the logs that are present, and recurrent networks have been trained to generate such
synthetic logs~\cite{zhang2018synthetic}, or masked autoencoders generate them during
pretraining~\cite{li2025wirmae}. In sequence learning more generally, explicit masks and
learned decay of the last observation let a network distinguish an observed value from an imputed
one~\cite{che2018grud}. Our representation follows the second line: it keeps absent stretches
absent, exposes availability through a mask, and replaces missing positions with a learned token,
while dropout of whole curves during training~\cite{srivastava2014dropout} exposes the network to
the missingness patterns it will meet on new wells. We also test the synthetic-log alternative
(Section~\ref{sec:ablmask}).

\subsection{Sequence Models, Attention Priors, Objectives, and Ensembles}
\label{sec:related-priors}
Patch-based Transformers~\cite{vaswani2017,patchtst} and masked pretraining~\cite{timemae} provide
strong time-series backbones, and adjacent geophysical tasks use hierarchical context
fusion~\cite{lou2025uhcf}, wavelet-domain multi-resolution Transformers~\cite{zhou2025wavelet,
wu2026awst}, attention-dilated convolutions~\cite{li2021addcnn}, Bayesian
uncertainty~\cite{feng2021bayesian}, and physics-guided domain adaptation~\cite{fei2026physicsgda}.
In well-log models a geological prior is often injected through a template bank computed from
training statistics; category-wise sequence correlation filters~\cite{zhang2025csc} capture
per-class sequential structure and are held fixed during training. We tested a related but
simpler device, a multi-curve filter bank whose response similarity biases attention, including
trained, frozen, and class-anchored filters; none improved the final system, which therefore
uses plain self-attention (Section~\ref{sec:ablgeap}). On the objective side, cost-sensitive learning~\cite{elkan2001}
motivates penalty-aware training and Bayes decoding, soft ordinal labels~\cite{diaz2019sord} the form
of the target, soft-label distillation~\cite{hinton2015} its KL term, and robust-loss and relabeling methods~\cite{frenay2014,uaiufmg} the
contrast with a documented confidence grade. Deep ensembles~\cite{lakshmi2017} justify pooling
seeded backbones, temperature scaling~\cite{guo2017} the calibration step, and selective
classification~\cite{geifman2017} the routing of uncertain rows. Benchmark methodology has received
renewed attention in neighboring tasks~\cite{cangucu2025bench}; the well-isolated retraining and
unified protocols here extend that line to well-log lithology.

\section{Proposed Method}
\label{sec:method}

\subsection{Overview}
\label{sec:overview}

\begin{figure*}[!tpb]
\centering
\includegraphics[width=\textwidth]{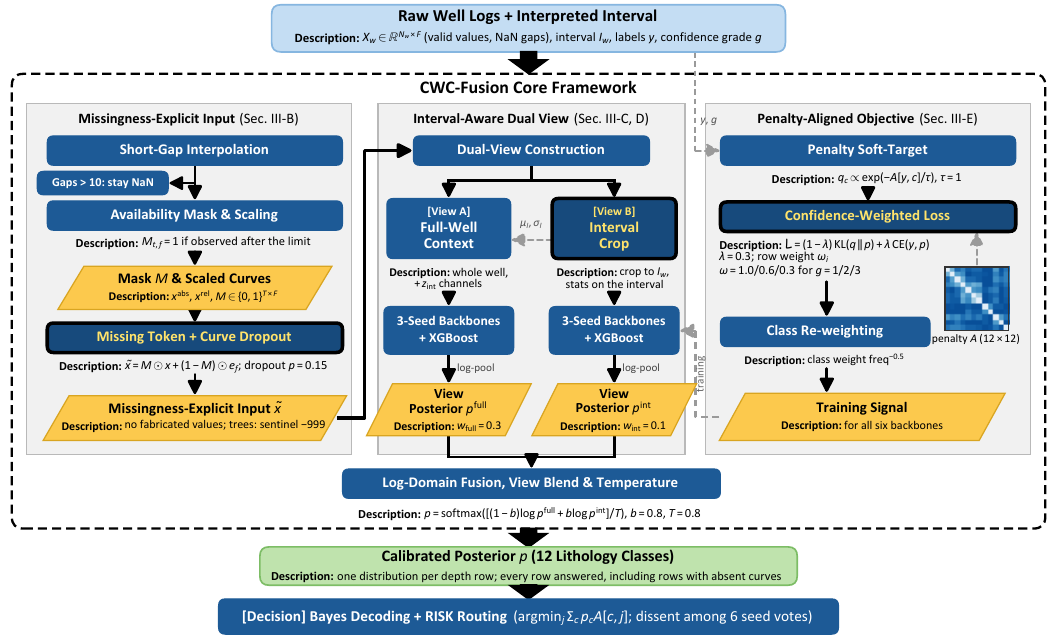}
\caption{Overall framework of CWC-Fusion. Blue boxes are processing steps (outlined boxes with
yellow text are the main components), yellow parallelograms are intermediate data, and dashed
arrows carry auxiliary information (interval statistics, labels and confidence grades, the penalty
matrix, and the training signal). Short gaps are interpolated and longer gaps stay missing; each
well enters as a full-well view and an interval view, each view fuses a three-seed backbone pool
with gradient-boosted trees, and the views are blended and calibrated with weights chosen on
validation wells.}
\label{fig:system}
\end{figure*}

A well is a depth-ordered sequence of rows indexed by $t$, each carrying $F$ curve values,
auxiliary table columns (formation and group codes, coordinates, well-level summaries), an
optional confidence grade, and a lithology label $y_t\in\{1,\dots,12\}$ where interpreted. A
request for a well comes with an interpreted interval $I_w=[d_{\mathrm{top}},d_{\mathrm{base}}]$;
in our experiments $I_w$ is the depth extent of the labels, so every labeled row lies inside it.
As illustrated in Fig.~\ref{fig:system}, CWC-Fusion (i)~builds a missingness-explicit
representation, (ii)~forms two views of each well, a full-well view and an interval view,
(iii)~trains for each view a pool of three seeded sequence backbones and a gradient-boosted tree
model under a confidence-weighted penalty-aligned objective, (iv)~fuses trees and backbones within
each view, blends the views, and calibrates the result with one temperature, and (v)~decodes with
the Bayes rule and routes rows on which the backbones disagree. All fusion, blend, and temperature
parameters are selected on validation wells.

\subsection{Missingness-Explicit Representation}
\label{sec:repr}

\emph{Interpolation limit:} After a five-sample median filter that removes spikes (five median
absolute deviations), each of eight core curves (GR, RHOB, NPHI, RDEP, DTC, PEF, SP, CALI) is
linearly interpolated only across interior gaps of at most $G=10$ samples ($\approx1.5$\,m at the
nominal 0.152\,m step); gaps at the ends of the log and longer interior gaps remain missing.
Section~\ref{sec:audit} quantifies what the unbounded rule that this replaces writes into the data.

\emph{Tree branch:} The tree learner receives the 70 engineered pointwise features of the original
pipeline, window statistics, formation context, and ratio features, with every remaining missing
value set to a sentinel ($-999$) below any physical value, so absent curves are now visible as
such to the trees.

\emph{Sequence branch:} Each of the $F=25$ curve channels (twenty logs and five ratios) is
represented as $x^{\mathrm{abs}}$, a robust global scale (training-well median and interquartile
range, clipped to $\pm8$), and $x^{\mathrm{rel}}$, a within-well $z$-score; missing entries are
first filled with a neutral value (training median or well median). A mask $M_{t,f}\in\{0,1\}$
marks entries available after the interpolation limit, and the network input for each scaled
branch $b$ is
\begin{equation}
\tilde x^{b}_{t,f} = M_{t,f}\,x^{b}_{t,f} + (1-M_{t,f})\,e^{b}_{f},
\label{eq:token}
\end{equation}
where $e^{b}_{f}$ is a learned missing token per branch and curve; the mask itself is concatenated
as an extra branch. A neutral fill alone is indistinguishable from a real reading at the median;
the token and the mask remove that ambiguity.

\emph{Curve dropout:} During training each curve of each window is removed with probability
$0.15$ by zeroing its values and its mask, so the token path is exercised on curves that are
present, and the backbone learns the fallback combinations it needs when a curve is absent at
deployment~\cite{srivastava2014dropout}.

\subsection{Interval-Aware Dual View}
\label{sec:dual}

\emph{Full-well view:} All rows of the well are kept as context. Besides
$x^{\mathrm{abs}}$, $x^{\mathrm{rel}}$, and $M$, the view carries
$x^{\mathrm{int}}=(x-\mu_{I_w})/\sigma_{I_w}$, a $z$-score whose statistics are computed over the
interpreted interval only. The model thus sees both the whole-well context and a normalization
that is not contaminated by uninterpreted top-hole sections.

\emph{Interval view:} The well is cropped to $I_w$ before any processing; interior unlabeled holes
inside $I_w$ are kept as context. Within-well statistics, tree features, and imputation are all
computed on the crop.

\emph{Fusion and blend:} Within view $v$, the three backbone distributions are pooled
geometrically into $p^{v}_{\mathrm{dn}}$ and fused with the tree distribution,
\begin{equation}\label{eq:fuse}
p^{v} \;=\; \mathrm{softmax}\bigl(w_v\log p^{v}_{\mathrm{xgb}} + (1-w_v)\log p^{v}_{\mathrm{dn}}\bigr),
\end{equation}
and the two views are blended and calibrated,
\begin{equation}\label{eq:blend}
p \;=\; \mathrm{softmax}\Bigl(\tfrac{1}{T}\bigl[(1-b)\log p^{\mathrm{full}} + b\log p^{\mathrm{int}}\bigr]\Bigr).
\end{equation}
The weights $w_v\in\{0,0.1,\dots,0.7\}$ and $b\in\{0,0.1,\dots,1\}$ minimize validation penalty
and $T$ minimizes validation negative log-likelihood~\cite{guo2017}; the selected values are
$w_{\mathrm{full}}=0.3$, $w_{\mathrm{int}}=0.1$, $b=0.8$, and $T=0.8$. Calibration is needed because
the interval-trained backbones are overconfident (expected calibration error 0.12--0.20 before
scaling); a single scalar removes this without changing the ranking of classes.

\subsection{Backbone}
\label{sec:backbone}

Each backbone embeds the concatenated branches with a width-5 convolution and GroupNorm, adds the
tabular context through FiLM conditioning, and applies two pre-norm Transformer layers of width
96 with eight heads on windows of 48 samples. Self-attention is unbiased; an attention bias
built from a multi-curve filter bank was tested and removed (Section~\ref{sec:ablgeap}). Each
backbone has about $0.25$\,M parameters.

\subsection{Penalty-Aligned Objective With Confidence Weighting}
\label{sec:objective}

The official score of predictions $\hat y$ is $S=-\frac{1}{N}\sum_i A[y_i,\hat y_i]$, with
$A\in\mathbb{R}^{12\times12}$ asymmetric and $A[c,c]=0$. Given a distribution $p(x)$, the Bayes
decision under this score is
\begin{equation}\label{eq:bayes}
\hat y(x) \;=\; \arg\min_j \sum_c p_c(x)\,A[c,j].
\end{equation}
For label $y$ the training target is $q^{(\tau)}_c\propto\exp(-A[y,c]/\tau)$, the soft ordinal
encoding~\cite{diaz2019sord} with the penalty row as class distance, and the loss is
\begin{equation}
\mathcal{L} \;=\; (1-\lambda)\,\mathrm{KL}\bigl(q^{(\tau)}\,\|\,p\bigr) + \lambda\,\mathrm{CE}(y,p),
\label{eq:loss}
\end{equation}
with $\lambda=0.3$ and $\tau=1$. The KL term carries the class-adjacency structure of $A$ into
training while the cross-entropy keeps the target sharp. Rows are weighted by
$\omega_i=1.0/0.6/0.3$ for confidence grades $1/2/3$ (uncovered rows $\omega_i=1$), and classes by
$\mathrm{freq}^{-0.5}$. Two facts motivate the confidence weighting: 97.3\% of Tuff labels carry
the lowest grade, and the share of mid-grade labels is 24.5\% on the extrapolation wells against
9.6\% on training wells, so label reliability varies spatially.

\subsection{Uncertainty Routing and Training Regime}
\label{sec:regime}

\emph{Routing:} For each row the six backbones (three per view) cast argmax votes; RISK is the
number of votes that dissent from the majority. Rows above a RISK threshold go to review. The
signal needs no labels and no extra training.

\emph{Training:} Backbones use GroupNorm~\cite{wu2018groupnorm} and are trained for 30 epochs with linear warmup, cosine decay, a
step-level exponential moving average, and dual-track (raw/EMA) checkpoint selection on dense
validation penalty, with seeds $\{42,43,49\}$; categorical vocabularies are built from training
wells only. The tree learner is XGBoost~\cite{chen2016xgb} with 800 trees of depth 8, learning rate
0.05, subsample 0.85, and column subsample 0.8.

\section{Experiments}
\label{sec:experiments}

\subsection{Study Area}
\label{sec:study}
\begin{figure}[!t]
\centering
\includegraphics[width=\linewidth]{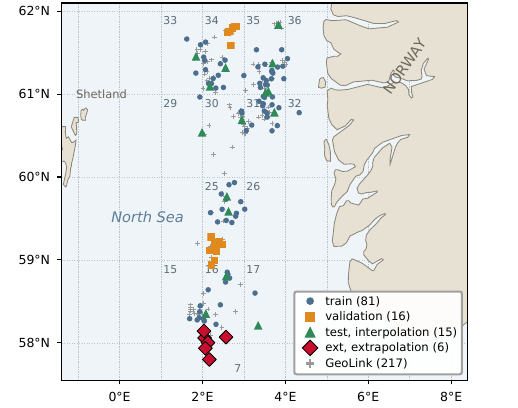}
\caption{Location of the 118 FORCE~2020 wells by split, with the GeoLink wells that have
coordinates (grey). Numbers mark Norwegian quadrants; coastline from Natural Earth.}
\label{fig:location}
\end{figure}

The FORCE~2020 wells lie in the Norwegian North Sea between $57.8^\circ$N and $61.8^\circ$N
(Fig.~\ref{fig:location}), from quadrants 7 and 15--17 in the south through 25--26 and 29--32 to
33--36 in the north. Their labeled intervals sample a Permian-to-Neogene succession. Where the
released picks assign a lithostratigraphic group~\cite{npdpicks} (77\% of labeled rows), several
classes are confined to one unit: all Chalk lies in the Shetland Group (Upper Cretaceous to lowermost
Paleocene), all Halite and 96\% of Anhydrite in the Upper Permian Zechstein Group, and 97\% of Tuff
in the Paleocene--lower Eocene Rogaland Group; Marl and Limestone are also mostly Shetland Group
(55\% and 70\%). Dolomite is the exception, spread over the Zechstein (30\%), Hordaland (29\%), and
Shetland (22\%) groups, which is consistent with its failure in every configuration
(Section~\ref{sec:main}). At the southern edge of the data (quadrants 7 and 16) the Jurassic is
represented by the Vestland and Tyne groups instead of the Viking and Dunlin groups, which carry
25\% of group-assigned training rows; this is where the extrapolation wells lie
(Section~\ref{sec:settings}).

\subsection{Experimental Settings}
\label{sec:settings}

\emph{Data and split:} We use the FORCE~2020 release~\cite{force2020}: 118 Norwegian offshore
wells, 2.34\,M sampled depths of which 1.43\,M are labeled, twenty log curves, and a per-row
confidence grade $\{1,2,3\}$ covering 83\% of labeled training rows.

\emph{Split design:} The unit of the split is the well, not the depth row, and the partition is
produced by a fixed rule from well locations and formation picks without reading any label, so that
each held-out set represents one deployment scenario (Fig.~\ref{fig:location}). \emph{Ext} (6
wells) represents a new area: it is one of the two six-well neighborhoods farthest on average from
all other wells, with every member at least the median inter-well spacing (7.7\,km) from any remaining well.
\emph{Val} (16 wells) consists of whole spatial blocks of a $k$-means partition of the remaining
well locations, so that model selection faces a well- and block-level shift rather than neighboring
rows or wells. \emph{Test} (15 wells) represents infill wells drilled among interpreted ones: the
wells nearest the centroids of the other blocks, with no test well inside a validation block.
Among the feasible partitions, the one whose test formation mix best matched training and
validation and whose test wells were spread most evenly was kept; no sidetrack is separated from
its parent borehole. The resulting sets differ as intended. Test wells lie a median 8.5\,km from the nearest
training well, the spacing among training wells themselves (7.8\,km), and match training in class
mix and curve coverage. Ext wells lie 24.9\,km away at the southern margin and differ in stratigraphy
(Section~\ref{sec:study}), class mix (9.1\% Chalk against 0.6\%), curve coverage (RHOB present on
46\% of labeled rows against 89\%), and label grade (24.4\% mid-grade against 9.5\%); validation
wells lie 30.6\,km away. Test and ext have 219{,}898 and 48{,}502 evaluated rows, i.e.\ every
labeled row with a recorded depth (504 and 7{,}597 labeled rows have no depth and are excluded for
every system). Two transductive elements
are declared:
within-well normalization uses the whole well or the whole interval (competition convention), and
the interpreted interval of a test well, which we treat as a deployment input, is taken from the
extent of its labels. The formation-mix criterion of the split used test-well covariates, so test
and ext are development holdouts rather than untouched external sets.

\emph{Metrics:} Penalty is the primary metric. We also report accuracy, macro-F1 over the classes
present, balanced accuracy, log loss, expected calibration error (ECE)~\cite{guo2017}, macro
AUROC, boundary F1 within $\pm2$ rows, and segment-length MAE. Depth rows within a well are
correlated, so paired comparisons resample wells with replacement (1000 draws).

\emph{Selection protocol:} Inputs, imputation, protocol, backbone architecture, tree model, the
fusion weights $w_v$, the blend weight $b$, and the decoding rule are chosen by validation penalty
on the 16 validation wells, the best candidate winning; test and ext are read only after
selection. The temperature $T$ is a calibration step, fitted by validation negative
log-likelihood and always applied. The training objective, the penalty-soft-label target with
confidence-grade sample weights, is fixed by the task definition (the scoring matrix and the
organizers' confidence grade) and is not a selection candidate; its parts are evaluated by
ablation (Section~\ref{sec:ablobj}).

\emph{Competitors:} The ten model families of a published benchmark~\cite{uaiufmg}, Random Forest
among them, are retrained
on our training wells with their published configurations (four curves GR/RHOB/NPHI/DTC, window
50, 100 epochs, their scaling); because those pipelines require all four curves, we report a
\emph{complete-row} protocol (only rows where all four are present), an \emph{all-row} protocol, in which every labeled row must be answered whatever curves were logged
(unanswered rows are charged the expected penalty of a uniform guess,
$\bar A[y]=\frac{1}{12}\sum_j A[y,j]$, receive a uniform distribution for log loss, ECE, and AUROC,
and count as wrong for the label metrics), and a \emph{retrained} protocol in which eight competitor
families are retrained on every labeled row with interpolated inputs.

\subsection{Audit of the Legacy Imputation}
\label{sec:audit}

Table~\ref{tab:audit} measures what unbounded interpolation writes into labeled rows. For every
curve that exists somewhere in a well, all missing rows of that well receive a value: the first
or last reading is copied outward as a constant, and interior gaps of any length are bridged by a
straight line. Of the synthetic NPHI, RHOB, and PEF values, 87--98\% on test and all of them on ext
are edge copies, and fewer than 0.2\% fill a gap of ten samples or less, so the usual justification
that short gaps are physically
estimable does not describe what the step does. On the extrapolation wells more than half of the
labeled rows carry fabricated density and neutron values.

\begin{table}[!t]
\centering
\caption{Share of evaluated labeled rows whose value is synthetic under the legacy preprocessing
(unbounded interpolation), and the share of those synthetic values that are constant edge copies.}
\label{tab:audit}
\small
\begin{tabular}{l cc cc}
\toprule
& \multicolumn{2}{c}{test} & \multicolumn{2}{c}{ext} \\
\cmidrule(lr){2-3}\cmidrule(lr){4-5}
Curve & synthetic & edge copies & synthetic & edge copies \\
\midrule
NPHI & 32.9\% & 87\% & 53.2\% & 100\% \\
RHOB & 16.0\% & 98\% & 53.7\% & 100\% \\
PEF  & 24.7\% & 98\% & 14.1\% & 100\% \\
DTC  & 2.0\%  & 78\% & 10.7\% & 5\% \\
SP   & 4.0\%  & 84\% & 0.2\%  & 0\% \\
\bottomrule
\end{tabular}
\end{table}

The same audit explains the interpreted interval. Unlabeled rows are 2--7\% interior holes and
93--98\% rows outside $I_w$; outside the interval RHOB is present on 13\% of rows and NPHI on 9\%,
against 89\% and 76\% inside. A label-free rule based on log availability (GR with RHOB or NPHI
present) recovers only 88.5\% of the labeled rows while admitting 23\% of the unlabeled ones, so
the interval has to be supplied as an input rather than inferred from the logs.

\subsection{Main Results}
\label{sec:main}

Table~\ref{tab:main} compares CWC-Fusion with its four components, each tree model and each
backbone pool alone. CWC-Fusion has the best penalty on both blocks and is best in six of nine
metrics on each: on test in penalty, accuracy, macro-F1, balanced accuracy, log loss, and AUROC,
and on ext in penalty, accuracy, macro-F1, log loss, AUROC, and boundary F1. No component alone
reaches the fused system: the trees are better calibrated, the interval backbone
is the strongest single component on ext, and the full-well backbone has the best boundary F1 on
test, consistent with the capability division that motivates fusion. Removing the trees from both
views (with the blend and temperature unchanged) costs $0.020$ $[0.012,0.027]$ on test and $0.031$
$[0.020,0.062]$ on ext. Seed pooling matters as well: the same system built from a single seed per
view scores $-0.502$, $-0.505$, and $-0.483$ on test and $-0.355$, $-0.379$, and $-0.355$ on ext,
so the three-seed pool is better than the average single-seed system by $0.028$ and $0.048$.
Decoding is a minor factor: validation prefers the Bayes rule of Eq.~\eqref{eq:bayes} over argmax
($-0.601$ against $-0.606$), whereas on test and ext argmax would have scored $-0.464$ and $-0.309$,
$0.005$ and $0.007$ better; we report the validation-selected rule.

\begin{table*}[!t]
\centering
\caption{Nine-metric comparison of \method{} and its components on all labeled rows
(well-isolated split). pen = penalty (closer to 0 is better), mF1 = macro-F1, balA = balanced accuracy,
logl = log loss, bF1 = boundary F1@$\pm2$, seg = segment-length MAE in rows. Best in bold.}
\label{tab:main}
\setlength{\tabcolsep}{1.5pt}\scriptsize
\begin{tabular}{l ccccccccc c ccccccccc}
\toprule
& \multicolumn{9}{c}{\textbf{test} (15 wells)} & & \multicolumn{9}{c}{\textbf{ext} (6 wells)} \\
\cmidrule{2-10}\cmidrule{12-20}
& pen & acc & mF1 & balA & logl & ECE & AUC & bF1 & seg & & pen & acc & mF1 & balA & logl & ECE & AUC & bF1 & seg \\
\midrule
XGB, full-well view & $-$.5026 & .8060 & .5970 & .5716 & .5830 & .0496 & .9433 & .3472 & 11.9 & & $-$.5112 & .7926 & .5299 & .5461 & .5968 & .0479 & .9283 & .2738 & 29.8 \\
XGB, interval view & $-$.5032 & .8083 & .6137 & .5973 & .5819 & \best{.0375} & .9453 & .3395 & 11.4 & & $-$.4977 & .7947 & .5166 & \best{.5626} & .6152 & \best{.0468} & .9321 & .2917 & \best{28.7} \\
Backbones, full-well view & $-$.5171 & .7940 & .5957 & .6104 & .8410 & .2302 & .9402 & \best{.4143} & 10.1 & & $-$.3960 & .8215 & .4915 & .5289 & .7852 & .2660 & .9262 & .3398 & 31.1 \\
Backbones, interval view & $-$.5038 & .8011 & .5849 & .6206 & .8466 & .2597 & .9377 & .3877 & \best{8.6} & & $-$.3490 & .8405 & .5253 & .5189 & .7977 & .3027 & .9414 & .3273 & 37.4 \\
\method{} & \best{$-$.4685} & \best{.8177} & \best{.6271} & \best{.6318} & \best{.5514} & .0461 & \best{.9515} & .3940 & 10.3 & & \best{$-$.3154} & \best{.8571} & \best{.5630} & .5595 & \best{.4839} & .0955 & \best{.9480} & \best{.3493} & 33.9 \\
\bottomrule
\end{tabular}
\end{table*}

\emph{External benchmark:} Table~\ref{tab:external} compares CWC-Fusion with the ten retrained
families on one common row set, the rows that all ten competitors answer (146{,}000 test rows,
66.4\%, and 22{,}050 ext rows, 45.5\%; individual competitors answer up to 66.7\% and 45.9\%).
CWC-Fusion has the lower penalty in all 20 comparisons, and the paired interval excludes zero in
all 20; the smallest margins are $+0.137$ over AdaBoost-Transformer on test and $+0.176$ over MLP
on ext. Appendix~\ref{app:nine} reports all nine metrics on these rows.

\begin{table}[!t]
\centering
\caption{Complete-row protocol: penalty on the rows answered by all ten competitors (146{,}000
test and 22{,}050 ext rows), and the paired \method-minus-competitor difference with
well-clustered 95\% interval. \method{} scores $-0.495$ (test) and $-0.455$ (ext) on these rows.}
\label{tab:external}
\setlength{\tabcolsep}{1.6pt}\scriptsize
\begin{tabular}{l c c c c}
\toprule
& \multicolumn{2}{c}{test} & \multicolumn{2}{c}{ext} \\
\cmidrule(lr){2-3}\cmidrule(lr){4-5}
Competitor & pen & $\Delta$ [95\% CI] & pen & $\Delta$ [95\% CI] \\
\midrule
AdaBoost-Trans. & $-$0.632 & $+$0.137 [0.042, 0.247] & $-$0.656 & $+$0.200 [0.030, 0.572] \\
XGB (4 curves) & $-$0.683 & $+$0.188 [0.074, 0.319] & $-$0.672 & $+$0.217 [0.032, 0.290] \\
MLP & $-$0.685 & $+$0.190 [0.088, 0.299] & $-$0.631 & $+$0.176 [0.021, 0.250] \\
Random Forest & $-$0.685 & $+$0.190 [0.076, 0.317] & $-$0.736 & $+$0.280 [0.017, 0.381] \\
HNFCL & $-$0.745 & $+$0.250 [0.107, 0.420] & $-$0.794 & $+$0.338 [0.183, 0.447] \\
BiGRU & $-$0.797 & $+$0.302 [0.170, 0.486] & $-$0.734 & $+$0.279 [0.146, 0.752] \\
BiLSTM & $-$0.795 & $+$0.300 [0.166, 0.480] & $-$0.797 & $+$0.342 [0.184, 0.750] \\
CNN & $-$0.798 & $+$0.304 [0.164, 0.492] & $-$0.734 & $+$0.278 [0.138, 0.745] \\
ResNet18 & $-$0.983 & $+$0.489 [0.365, 0.645] & $-$1.129 & $+$0.674 [0.490, 1.348] \\
Naive Bayes & $-$1.038 & $+$0.543 [0.325, 0.831] & $-$0.827 & $+$0.371 [0.234, 0.457] \\
\bottomrule
\end{tabular}
\end{table}

\begin{figure*}[!t]
\centering
\includegraphics[width=0.72\textwidth]{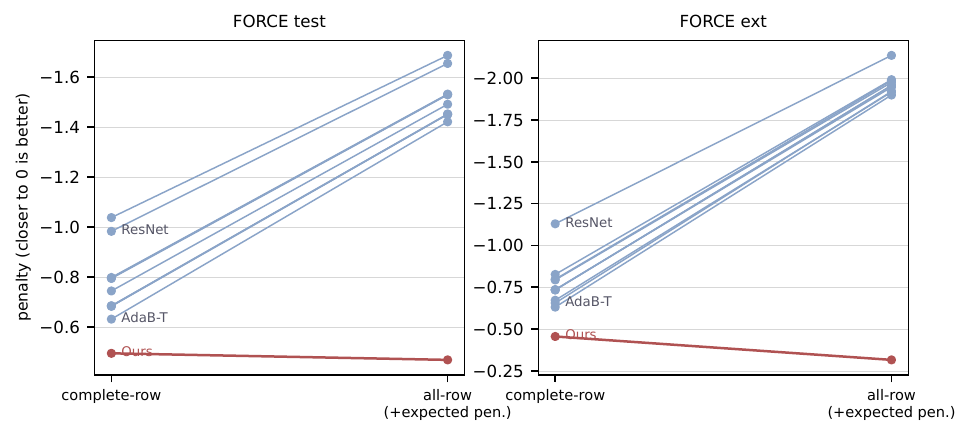}
\caption{Complete-row versus all-row penalty for every system (red = \method{}). Published
competitor scores collapse once every row must be answered; \method{} answers every row natively.}
\label{fig:protocols}
\end{figure*}

\emph{All-row protocol:} A deployed system must answer every labeled row of the interval,
whatever curves were logged, so Table~\ref{tab:unified} scores every system on all 219{,}898 test
and 48{,}502 ext rows with all nine metrics. The published competitors answer only the rows where
their four curves are present (66.4--66.7\% of test and 45.5--45.9\% of ext rows) and score between
$-1.42$ and $-1.69$ on test and between $-1.90$ and $-2.14$ on ext, against $-0.469$ and $-0.315$ for
CWC-Fusion (Fig.~\ref{fig:protocols}). The charging rule makes that gap partly a statement about
coverage, so we also retrained eight families on every labeled row with within-well interpolation of
their four curves and, for the tabular ones, per-curve missingness indicators. Retraining closes most
of the coverage gap: the best retrained competitors reach $-0.692$ on test (Random Forest with
indicators) and $-0.588$ on ext (XGB with interpolation). CWC-Fusion remains ahead by $+0.224$
$[+0.107,+0.345]$ and $+0.273$ $[+0.132,+0.373]$, and the paired interval against every one of the
eight retrained families excludes zero on both blocks (the recurrent, convolutional, and residual
models answer 99.7--99.8\% of rows, their windowing dropping a few edge samples, which count as
unanswered). Across the nine metrics CWC-Fusion is best in eight on test and seven on ext. Against
the best value any competitor reaches in each column, accuracy rises from $0.747$ to $0.818$ on test
and from $0.764$ to $0.857$ on ext, macro-F1 from $0.404$ to $0.627$ and from $0.366$ to $0.563$,
balanced accuracy from $0.377$ to $0.632$ and from $0.408$ to $0.559$, and boundary F1 from $0.296$ to
$0.394$ and from $0.277$ to $0.349$. The exceptions are ECE, where the four-curve sequence models are
better calibrated but far less accurate (BiGRU on test: ECE $0.018$, accuracy $0.714$), and the ext
segment-length MAE, a per-well average over six wells (Appendix~\ref{app:nine}). This residual
reflects the whole pipeline, twenty curves and tabular context against four, sequence models, and
fusion, rather than missing-row handling alone.

\begin{table*}[!t]
\centering
\caption{All-row protocol: nine metrics on every labeled row (219{,}898 test and 48{,}502 ext rows),
whatever curves were logged. Retrained: the best data-pipeline variant per family and block by penalty
(interpolated inputs, with or without missingness indicators). Published pipelines answer 66.4--66.7\%
of test and 45.5--45.9\% of ext rows; unanswered rows are charged $\bar A[y]$, receive a uniform
distribution, and count as wrong. $^*$ = one-hot pseudo-probabilities. Metric abbreviations as in
Table~\ref{tab:main}. Best in bold.}
\label{tab:unified}
\setlength{\tabcolsep}{1.5pt}\scriptsize
\begin{tabular}{l ccccccccc c ccccccccc}
\toprule
& \multicolumn{9}{c}{\textbf{test} (15 wells)} & & \multicolumn{9}{c}{\textbf{ext} (6 wells)} \\
\cmidrule{2-10}\cmidrule{12-20}
& pen & acc & mF1 & balA & logl & ECE & AUC & bF1 & seg & & pen & acc & mF1 & balA & logl & ECE & AUC & bF1 & seg \\
\midrule
\method{} & \best{$-$.469} & \best{.818} & \best{.627} & \best{.632} & \best{.551} & .046 & \best{.952} & \best{.394} & \best{10.3} &  & \best{$-$.315} & \best{.857} & \best{.563} & \best{.559} & \best{.484} & .096 & \best{.948} & \best{.349} & 33.9 \\
\midrule
\multicolumn{20}{l}{\emph{Retrained on every row (interpolated inputs, best variant per family and block)}} \\
XGB & $-$.709 & .747 & .404 & .377 & .825 & .056 & .877 & .273 & 20.3 &  & $-$.588 & .745 & .366 & .408 & .787 & .074 & .897 & .257 & 46.9 \\
MLP & $-$.738 & .731 & .354 & .347 & .834 & .045 & .861 & .278 & 16.8 &  & $-$1.004 & .640 & .322 & .349 & .898 & .084 & .893 & .250 & 46.4 \\
Random Forest & $-$.692 & .747 & .350 & .326 & .827 & .110 & .867 & .280 & 18.1 &  & $-$.599 & .746 & .297 & .337 & .732 & .124 & .919 & .277 & 42.2 \\
Naive Bayes & $-$1.062 & .621 & .235 & .257 & 1.127 & .066 & .789 & .295 & 20.0 &  & $-$.635 & .745 & .225 & .274 & .798 & .115 & .824 & .269 & \best{27.6} \\
CNN & $-$.846 & .699 & .293 & .286 & .951 & .020 & .824 & .141 & 19.9 &  & $-$.643 & .754 & .322 & .348 & .807 & .040 & .864 & .144 & 49.1 \\
BiLSTM & $-$.841 & .694 & .331 & .321 & .927 & .022 & .847 & .229 & 25.0 &  & $-$.623 & .759 & .257 & .278 & .774 & .054 & .891 & .198 & 54.9 \\
BiGRU & $-$.804 & .714 & .339 & .333 & .891 & \best{.018} & .855 & .230 & 26.6 &  & $-$.604 & .764 & .258 & .278 & .739 & .074 & .905 & .194 & 55.3 \\
ResNet18 & $-$.933 & .666 & .307 & .295 & 1.504 & .140 & .667 & .190 & 16.3 &  & $-$1.153 & .592 & .203 & .234 & 2.260 & .234 & .666 & .162 & 50.9 \\
\midrule
\multicolumn{20}{l}{\emph{Published pipelines (four complete curves required; unanswered rows charged)}} \\
AdaBoost-T$^*$ & $-$1.422 & .504 & .327 & .289 & 5.260 & .183 & .624 & .289 & 16.9 &  & $-$1.921 & .318 & .258 & .253 & 5.127 & .159 & .560 & .271 & 188.2 \\
XGB & $-$1.452 & .496 & .344 & .295 & 1.364 & .050 & .769 & .271 & 17.3 &  & $-$1.917 & .323 & .335 & .319 & 1.776 & .040 & .735 & .253 & 49.3 \\
MLP & $-$1.453 & .496 & .336 & .285 & 1.363 & .051 & .764 & .268 & 17.9 &  & $-$1.899 & .320 & .357 & .333 & 1.769 & .052 & .758 & .247 & 54.4 \\
Random Forest & $-$1.452 & .495 & .343 & .294 & 1.361 & .056 & .774 & .274 & 17.8 &  & $-$1.946 & .310 & .311 & .289 & 1.752 & .041 & .746 & .248 & 73.2 \\
HNFCL$^*$ & $-$1.492 & .488 & .320 & .289 & 5.764 & .201 & .622 & .267 & 20.9 &  & $-$1.975 & .302 & .268 & .261 & 5.670 & .181 & .545 & .244 & 197.3 \\
BiGRU & $-$1.531 & .465 & .307 & .278 & 1.397 & .050 & .765 & .218 & 39.0 &  & $-$1.956 & .306 & .233 & .221 & 1.809 & .039 & .689 & .200 & 249.1 \\
BiLSTM & $-$1.530 & .468 & .286 & .257 & 1.404 & .035 & .757 & .203 & 47.0 &  & $-$1.985 & .300 & .217 & .203 & 1.838 & .049 & .668 & .187 & 408.0 \\
CNN & $-$1.533 & .470 & .271 & .237 & 1.426 & .053 & .745 & .153 & 16.7 &  & $-$1.956 & .306 & .255 & .248 & 1.784 & \best{.036} & .706 & .155 & 391.5 \\
ResNet18 & $-$1.655 & .429 & .254 & .228 & 1.827 & .090 & .631 & .177 & 18.1 &  & $-$2.136 & .248 & .174 & .171 & 2.227 & .093 & .567 & .160 & 29.4 \\
Naive Bayes & $-$1.688 & .415 & .246 & .223 & 1.617 & .048 & .705 & .296 & 15.1 &  & $-$1.991 & .301 & .251 & .225 & 1.836 & .050 & .693 & .272 & 134.3 \\
\bottomrule
\end{tabular}
\end{table*}

\begin{figure}[!t]
\centering
\includegraphics[width=0.95\linewidth]{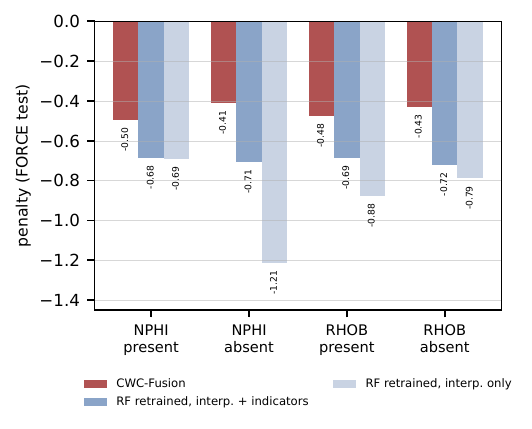}
\caption{Penalty by curve availability on all evaluated FORCE test rows: \method{} and the best
retrained competitor (Random Forest retrained on
interpolated inputs with and without missingness indicators).}
\label{fig:missing}
\end{figure}

\emph{Rows with absent curves:} Fig.~\ref{fig:missing} splits the test rows by curve availability.
CWC-Fusion scores $-0.497$ and $-0.476$ where NPHI and RHOB are present and $-0.411$ and $-0.429$
where they are absent. The best retrained competitor, Random Forest with interpolated inputs and missingness indicators,
scores $-0.685$ to $-0.719$ in every stratum; without the indicators, interpolation alone collapses
on absent-curve rows (Random Forest $-1.215$, XGB $-1.084$ without NPHI).

\begin{figure*}[!t]
\centering
\includegraphics[width=0.92\textwidth]{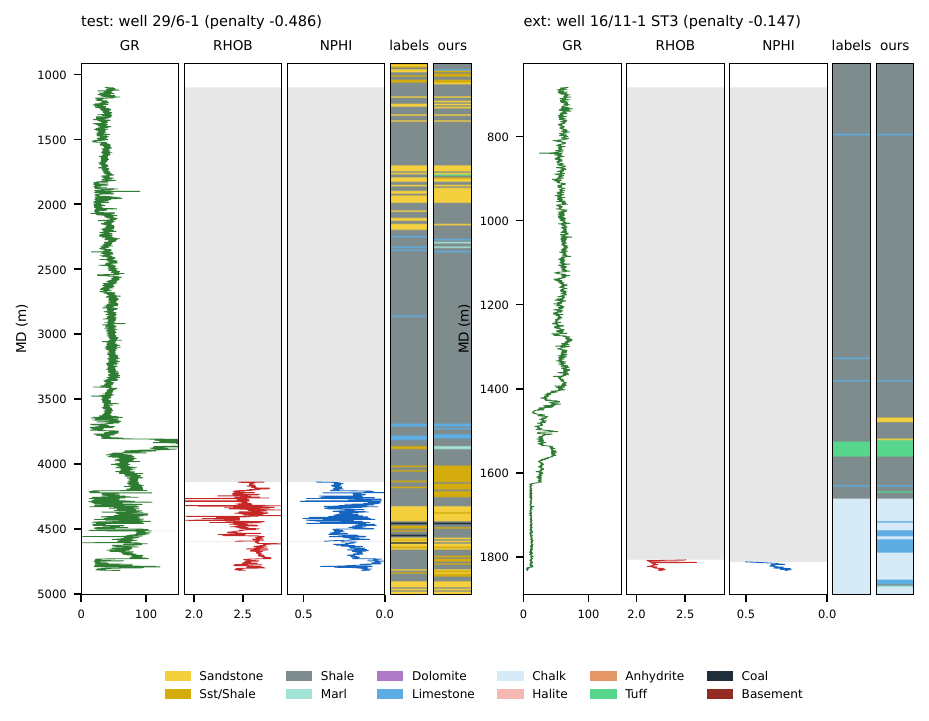}
\caption{Depth tracks for the test and ext wells with the largest share of rows without RHOB or
NPHI (selection rule fixed in advance). Grey bands mark depths where a curve is absent; the two
columns on the right are the interpreted labels and \method{}.}
\label{fig:tracks}
\end{figure*}

\emph{Per-class behavior:} Table~\ref{tab:perclass} reports recall and F1 per lithology. Halite,
Shale, and Sandstone are recognized best on test; Chalk reaches F1 $0.800$ on test and $0.726$ on
ext, where it is fifteen times more frequent than in training, and Tuff $0.919$ on ext. The mixed
Sandstone/Shale class (F1 $0.408$ and $0.317$) and Marl ($0.364$ and $0.588$) remain hard.
Dolomite is the failure mode: test recall $0.036$, ext recall zero, and no Dolomite row is
predicted with confidence $\geq0.8$. Halite is recognized almost perfectly on test (recall
$0.988$) but not on the 20 ext rows. Fig.~\ref{fig:tracks} shows the test and ext wells with the
largest share of rows without density or neutron logs; these logs are absent over about 3000\,m
of the test well and 1100\,m of the ext well, the stretches that the legacy step would have filled
with a constant copy of the first reading.

\begin{table}[!t]
\centering
\caption{Per-class recall and F1 of \method{}; $n$ = labeled rows. Basement does not occur in
the evaluation wells.}
\label{tab:perclass}
\setlength{\tabcolsep}{3pt}\scriptsize
\begin{tabular}{l r cc r cc}
\toprule
& \multicolumn{3}{c}{test} & \multicolumn{3}{c}{ext} \\
\cmidrule(lr){2-4}\cmidrule(lr){5-7}
Class & $n$ & recall & F1 & $n$ & recall & F1 \\
\midrule
Sandstone & 33872 & .787 & .802 & 5403 & .772 & .811 \\
Sst./Shale & 19340 & .408 & .408 & 2303 & .274 & .317 \\
Shale & 144081 & .906 & .902 & 31091 & .978 & .952 \\
Marl & 4259 & .399 & .364 & 850 & .604 & .588 \\
Dolomite & 193 & .036 & .068 & 80 & .000 & .000 \\
Limestone & 8492 & .587 & .649 & 3937 & .653 & .630 \\
Chalk & 2575 & .713 & .800 & 4400 & .655 & .726 \\
Halite & 3899 & .988 & .948 & 20 & .000 & .000 \\
Anhydrite & 223 & .686 & .667 & --- & & \\
Tuff & 2105 & .806 & .596 & 369 & .943 & .919 \\
Coal & 859 & .634 & .696 & 49 & .714 & .686 \\
\bottomrule
\end{tabular}
\end{table}

\subsection{Ablation Studies}
\label{sec:ablation}

All ablations use the same split, three seeds per arm, and validation-selected fusion weights;
Tables~\ref{tab:ablmask}--\ref{tab:ablview} report fused penalty.

\subsubsection{Imputation and Mask Design}
\label{sec:ablmask}
Table~\ref{tab:ablmask} compares eight designs on the full-well protocol. Removing the fabricated
values without telling the network (neutral fill, no mask) loses $0.02$ on both blocks, which shows
that the edge copies carried information, roughly the well's own curve level. Concatenating the
mask recovers part of it, the learned token more on test, and curve dropout yields the best
validation score by a wide margin, $-0.626$ against $-0.657$ for legacy fill, while
matching it on test and ext. Adding a mask on top of the fabricated values is the worst
combination on validation and on ext ($-0.064$). Predicting absent curves from present ones with
a regressor fitted on training wells, a synthetic-log imputation, gives the best ext score of any
design ($-0.320$) but a worse validation score, so the selection rule rejects it; we report it
because it is the natural alternative. Tree-only experiments show the same pattern: with the
interpolation limit the XGB model loses $0.09$ on ext unless absent curves are filled by the
synthetic-log regressor, which restores $-0.427$.

\begin{table}[!t]
\centering
\caption{Imputation and mask design (full-well protocol, fused system). val is the selection
criterion; $\Delta$ is relative to legacy fill, the unbounded interpolation of
Section~\ref{sec:audit}.}
\label{tab:ablmask}
\setlength{\tabcolsep}{3pt}\scriptsize
\begin{tabular}{l ccc cc}
\toprule
Design & val & test & ext & $\Delta$test & $\Delta$ext \\
\midrule
Legacy fill & $-$0.657 & $-$0.486 & $-$0.346 & --- & --- \\
Legacy fill $+$ mask & $-$0.673 & $-$0.489 & $-$0.410 & $-$0.004 & $-$0.064 \\
Limit 10, neutral fill & $-$0.640 & $-$0.506 & $-$0.367 & $-$0.020 & $-$0.022 \\
Limit 10, $+$ mask & $-$0.649 & $-$0.479 & $-$0.354 & $+$0.006 & $-$0.009 \\
Limit 10, $+$ mask $+$ token & $-$0.661 & \best{$-$0.473} & $-$0.371 & $+$0.013 & $-$0.025 \\
Limit 10, $+$ token $+$ curve dropout & \best{$-$0.626} & $-$0.487 & $-$0.360 & $-$0.001 & $-$0.014 \\
Synthetic log, no mask & $-$0.643 & $-$0.525 & $-$0.331 & $-$0.040 & $+$0.015 \\
Synthetic log $+$ mask & $-$0.661 & $-$0.492 & \best{$-$0.320} & $-$0.007 & $+$0.025 \\
\bottomrule
\end{tabular}
\end{table}

\subsubsection{Interval Protocol and Dual View}
\label{sec:ablview}
Table~\ref{tab:ablview} builds on the selected representation. Cropping to the interpreted
interval improves validation by $0.015$; adding interval-normalized channels to the full-well model
improves it by $0.011$ while keeping whole-well context. The blend of the two views is the best
validation configuration, and the temperature brings its ECE from $0.109/0.172$ to $0.038/0.080$
(test/ext) at a cost of $0.0005$ in validation penalty. The last two rows change the backbone: a
variant that keeps a frozen attention bias but drops its feature injection and test-time averaging
scores lower on validation ($-0.605$), and the variant without any attention bias is the best
validation configuration ($-0.601$), so it is the one reported in Table~\ref{tab:main}. The
frozen-bias variant would have scored $0.007$ better on ext; that number was read after selection
and is not used.

\begin{table}[!t]
\centering
\caption{Protocol, view blend, calibration, and backbone (fused penalty; val selects). TTA =
five-offset test-time averaging.}
\label{tab:ablview}
\setlength{\tabcolsep}{3pt}\scriptsize
\begin{tabular}{l ccc}
\toprule
System & val & test & ext \\
\midrule
Full-well view & $-$0.626 & $-$0.487 & $-$0.360 \\
Interval view & $-$0.611 & $-$0.511 & $-$0.338 \\
Full-well view $+$ interval channels (dual) & $-$0.615 & $-$0.484 & $-$0.373 \\
Blend full-well $+$ interval & $-$0.609 & $-$0.495 & $-$0.325 \\
Blend dual $+$ interval & $-$0.602 & $-$0.489 & $-$0.329 \\
\quad $+$ temperature & $-$0.603 & $-$0.486 & $-$0.330 \\
\quad frozen bias, no injection, no TTA, $+T$ & $-$0.605 & $-$0.469 & \best{$-$0.308} \\
\quad no attention bias, $+T$ (\method{}) & \best{$-$0.601} & \best{$-$0.469} & $-$0.315 \\
\bottomrule
\end{tabular}
\end{table}

\subsubsection{Components of the Final System}
\label{sec:ablobj}
Table~\ref{tab:ablcomp} removes one part of the objective at a time from both views of the final
system, retrains three seeds per view, and re-selects $w_v$, $b$, and $T$ on validation; it also
adds the frozen attention bias back and removes the tree branch. Removing the penalty-soft-label
target costs $0.039$ $[0.018,0.060]$ on test and $0.075$ on ext, while accuracy changes much less
($0.818\to0.799$ on test), the expected signature of trading accuracy for penalty. Removing the
confidence weighting costs $0.013$ $[-0.001,0.030]$ on test and $0.061$ on ext; in the full-well view
alone it costs $0.027$ $[0.013,0.041]$ on test and $0.095$ $[0.037,0.148]$ on ext, and it worsens
validation in each view ($-0.621\to-0.625$ full-well, $-0.601\to-0.604$ interval). On the fused
validation score, however, removing the confidence weighting is a tie ($-0.600$ against $-0.601$)
and removing the penalty-soft-label target is better ($-0.590$). The objective is therefore exactly
the kind of component that the 16 validation wells cannot judge, which is why the protocol fixes it
by the task definition instead of selecting it (Section~\ref{sec:experiments}): the validation wells
carry a mid-grade label share of 11.5\%, close to the training wells (9.6\%), against 24.5\% on
ext, and only 58.5\% of their labeled rows carry a confidence grade. Adding the attention bias back
changes no block beyond noise. The tree branch matters on both blocks (Section~\ref{sec:main}).

\begin{table*}[!t]
\centering
\caption{Component ablation of the final system (fused penalty; weights and temperature re-selected
on validation). $\Delta$ = variant minus final, paired well-bootstrap 95\% interval.}
\label{tab:ablcomp}
\setlength{\tabcolsep}{2pt}\scriptsize
\begin{tabular}{l c cc cc}
\toprule
Variant & val & test & $\Delta$test & ext & $\Delta$ext \\
\midrule
none (\method{}) & $-$0.601 & $-$0.469 & --- & $-$0.315 & --- \\
$-$ penalty-soft-label (CE only) & $-$0.590 & $-$0.507 & $-$0.039 [$-$0.060, $-$0.018] & $-$0.390 & $-$0.075 [$-$0.172, $+$0.033] \\
$-$ confidence weighting & $-$0.600 & $-$0.481 & $-$0.013 [$-$0.030, $+$0.001] & $-$0.377 & $-$0.061 [$-$0.147, $+$0.041] \\
\quad full-well view only ($\Delta$ vs.\ its final view) & $-$0.625 & $-$0.503 & $-$0.027 [$-$0.041, $-$0.013] & $-$0.459 & $-$0.095 [$-$0.148, $-$0.037] \\
$+$ frozen attention bias & $-$0.605 & $-$0.469 & $-$0.001 [$-$0.027, $+$0.022] & $-$0.308 & $+$0.007 [$-$0.015, $+$0.027] \\
$-$ tree branch ($w_v=0$) & --- & $-$0.488 & $-$0.020 [$-$0.027, $-$0.012] & $-$0.347 & $-$0.031 [$-$0.062, $-$0.020] \\
\bottomrule
\end{tabular}
\end{table*}

\subsubsection{Attention Bias: Tested and Removed}
\label{sec:ablgeap}
We also designed a similarity bias added to the self-attention logits,
$b_{tt'}=\alpha\cos(r_t,r_{t'})$ with $r_t=W[\sum_{f,k}g_{f,t+k}P_{c,f,k}]_{c=1}^{12}$, where $g$
is the within-well-scaled input, $P\in\mathbb{R}^{12\times F\times16}$ a filter bank, and $W$ a
$12\times12$ mixing; it was designed as a bank of learnable class templates and also injected its
responses as features. Four controlled experiments with the full-well backbone on legacy-filled
inputs, three seeds each, show that it does not work as such. First, removing the module costs $0.075$ $[0.004,0.156]$ of fused ext
penalty, so the bias matters. Second, keeping only the feature-injection path is equivalent to
removing the module ($\Delta=-0.001$), so the attention bias is the active path. Third, freezing
the filters and the mixing at their random initialization, leaving only $\alpha$ trainable, ties
the trained module ($-0.003$ $[-0.015,0.013]$ test, $+0.019$ $[-0.008,0.035]$ ext). Fourth, we
anchored each template to a class by an input-space distance score with an auxiliary
penalty-soft-label loss and class-mean initialization; across nine variants the templates became
reproducible across seeds (same-class cosine $0.93$--$0.97$ against $0.01$) and partly readable
(Coal selected DTC, DTS, and NPHI; Sandstone RHOB; Shale GR), but none improved penalty, and the
added errors in shale-dominated wells were Shale predicted as Sandstone/Shale, a level-based
confusion that a distance to a class mean cannot avoid when curve levels shift between wells. The
module is therefore a fixed similarity prior, not a learned geological dictionary. With the
missingness-explicit inputs and the dual view in place, even the frozen prior no longer helps:
the backbone without it is the best validation configuration (Table~\ref{tab:ablview}), and adding
it back changes no evaluation block beyond noise (Table~\ref{tab:ablcomp}). Its effect was
specific to the legacy inputs, and the final system omits it, together
with five-offset test-time averaging, which changed penalty by less than $0.001$ at five times the
inference cost.

\subsection{Uncertainty Routing}
\label{sec:routing}
\begin{figure*}[!t]
\centering
\includegraphics[width=0.70\textwidth]{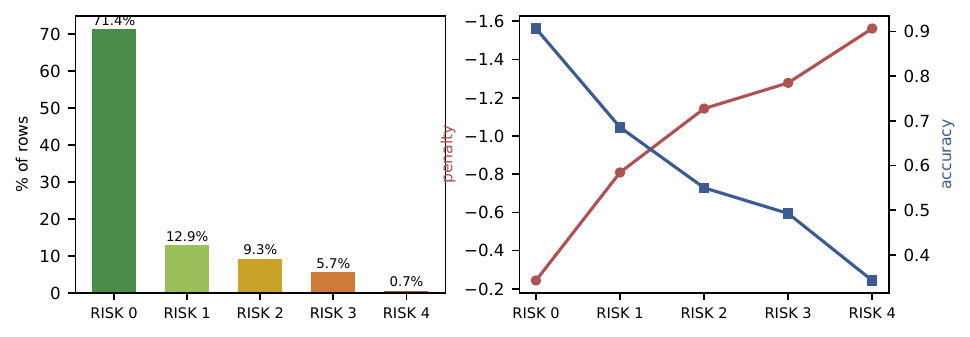}
\caption{Uncertainty routing on FORCE test. Left: share of rows per RISK level (dissenting votes
among six backbones). Right: penalty and accuracy per level.}
\label{fig:risk}
\end{figure*}

Fig.~\ref{fig:risk} shows RISK on test. The 71.3\% of rows on which all six backbones agree have
a 9.3\% error rate; the error rate rises monotonically to 65.8\% at four dissenting votes.
Routing every row with any dissent sends 28.7\% of test rows, carrying 63\% of the penalty, to
review and raises machine-direct accuracy from $0.818$ to $0.907$ (ext: 28.2\%, 65\%,
$0.857\to0.927$). For a smaller review budget, RISK $\geq2$ routes 15.7\% of test rows carrying
41\% of the penalty and raises machine-direct accuracy to $0.873$ (ext: 17.1\%, 47\%, $0.907$).

\subsection{Computational Cost}
\label{sec:cost}
Inference runs six backbones of about $0.25$\,M parameters each (one forward pass per row and
backbone) and two tree ensembles of 800 trees, followed by two log-pooling steps, a blend, and a
temperature. One backbone trains in 4--6 minutes on a single RTX~5090 GPU.

\subsection{Second Dataset}
\label{sec:geolink}
The GeoLink release~\cite{geolink} (223 Norwegian offshore wells, a 36-class commercial
interpretation mapped to the FORCE taxonomy, 43.5\% row agreement with FORCE on shared wells, 52\%
of depths labeled) tests the pipeline on a second source. We retrain both views with the FORCE
recipe on a geology-stratified 71/15/14/5 split and select every weight on GeoLink validation wells
(Table~\ref{tab:geolink}). Validation selects the interval view alone ($b=1$; the full-well view is
much weaker on GeoLink, ext $-1.590$) and, among two tree models, the GeoLink-specific one with
window statistics and formation tops, built under the same gap limit. The temperature is not carried over from FORCE ($T=0.8$) but
refitted by NLL on the GeoLink validation wells ($T=2.6$). With the frozen attention bias added,
the selected interval model scored $-1.369$, $-1.019$, and $-1.371$ before temperature. On the rows that all ten external families answer (93{,}900 test
and 16{,}100 ext rows) it leads all 20 comparisons, with 19 intervals excluding zero (the exception
is MLP on ext), by $0.18$--$0.47$ on test and $0.34$--$0.70$ on ext; under the all-row obligation the margins are $0.74$--$0.95$ and
$0.78$--$0.96$. GeoLink labels support only within-dataset comparisons (Appendix~\ref{app:geolink}).

\begin{table*}[!t]
\centering
\caption{GeoLink (second source): fused penalty before temperature scaling, with weights
selected on GeoLink validation wells.}
\label{tab:geolink}
\setlength{\tabcolsep}{3pt}\scriptsize
\begin{tabular}{l ccc}
\toprule
System & val & test & ext \\
\midrule
Full-well view, GeoLink trees & $-$1.436 & $-$1.068 & $-$1.590 \\
Interval view, FORCE-recipe trees & $-$1.448 & $-$1.143 & $-$1.483 \\
Interval view, GeoLink trees (selected) & \best{$-$1.383} & \best{$-$1.023} & \best{$-$1.367} \\
\bottomrule
\end{tabular}
\end{table*}

\subsection{Controlled Negative Results}
\label{sec:negative}
Table~\ref{tab:negative} condenses the rejected directions. Every entry is a same-split experiment
that failed the validation criterion or, for the components above, showed no effect when removed.

\begin{table}[!t]
\centering
\caption{Negative-result catalog (rejected on validation, or inert when removed).}
\label{tab:negative}
\begin{tabular}{p{2.4cm}p{5.6cm}}
\toprule
Axis & Rejected directions (evidence) \\
\midrule
Imputation & legacy fill $+$ mask; neutral fill without mask; synthetic-log imputation (best
ext, worse validation); global shale-baseline normalization (separability no better than raw);
local shale-baseline channels (validation $+0.022$, ext $-0.039$) \\
Attention bias & trainable filters (no better than frozen random filters); feature injection
(inert); class-anchored prototypes, nine variants (identifiable, not more accurate); prototypes on
shale-anchored inputs; frozen bias on the final inputs (lower validation) \\
Posterior / fusion & boundary-adaptive weights; $\beta$-sharpening; per-class weights; 3-way
pooling; Viterbi (over-smooths); test-time averaging (inert, $5\times$ cost) \\
Training & formation multi-task; penalty-margin loss; self-distillation; boundary head; receptive
field 96/192; depth 128; 50 epochs; confidence exponent 0.75 \\
Self-supervised / retrieval & masked curve modeling (degenerates to interpolation);
probability- and hidden-space retrieval residuals; GeoLink supervised pre-training (ext
$-0.24$) \\
Protocol & acquisition-gap isolation (no gaps exist in FORCE; inert); dropping unlabeled rows
without supplying the interval (uses the label mask at inference) \\
\bottomrule
\end{tabular}
\end{table}

\subsection{Discussion and Limitations}
\label{sec:discussion}

\emph{What the audit changes.} A common preprocessing step was supplying a large share of the
density and neutron values the models learned from. The fabricated values were not useless,
since removing them without compensation costs accuracy, but they made the inputs dishonest and
hid absent curves from the tree learner. A mask, a learned token, and curve dropout recover most
of the loss without any fabricated input (Table~\ref{tab:ablmask}); the copies keep a small edge on
ext, since they carry the well's own level, which the explicit representation must infer.

\emph{Why two views.} Normalizing over the interpreted interval removes uninterpreted top-hole
sections from per-well statistics; keeping the whole well as context preserves geometry the crop
removes. Neither view dominates: the interval view is stronger on ext, the full-well view on test
boundaries, and the blend is better than either on validation.

\emph{Limitations.} (i)~Validation gains transfer only partly: the imputation design selected on
validation improves it by $0.031$ over legacy fill but stays within $0.015$ of it on test and ext
(Table~\ref{tab:ablmask}); with 16 validation and 15/6 evaluation wells, selection noise is of the same order as the effects. The
validation wells also do not reproduce the label-confidence shift of the extrapolation wells
(Section~\ref{sec:ablobj}); a validation cluster drawn like the extrapolation block would let such
effects be measured before test and ext are read.
(ii)~Test and ext are development holdouts; split selection used test-well covariates, and many
variants were evaluated on them during development, although every reported choice was made on
validation. (iii)~The interpreted interval is an input; we take it from the extent of the labels,
and a label-free rule recovers it only partly. (iv)~Within-well and within-interval normalization
are transductive by competition convention. (v)~On GeoLink the blend reduces to the interval view.
(vi)~Dolomite remains the residual failure mode (test recall $0.036$, ext $0.000$, no
high-confidence prediction in any configuration); the class sits on a petrophysical continuum with
Limestone and Marl. (vii)~Single-seed systems are worse than the three-seed pool by $0.01$--$0.04$
on test and $0.04$--$0.06$ on ext, so the pool is part of the method rather than an optional
ensemble.

\section{Conclusion}
\label{sec:conclusion}

We presented CWC-Fusion, a lithology identification system that makes missing curves explicit,
treats the interpreted interval as an input, and aligns training with the asymmetric scoring
matrix and the interpreters' confidence. An audit showed that unbounded interpolation fabricates
density and neutron values on a third to a half of labeled rows; replacing it with a short-gap
limit, a mask, a learned token, and curve dropout, and combining a full-well and an interval view,
yielded a system that outperformed ten published model families under the complete-row and all-row protocols and the
eight of them retrained on every row.
Controlled ablations showed which parts carry the result and which do not: the penalty-soft-label
objective is the largest single component, whereas an attention bias built from trainable,
frozen, or class-anchored templates adds nothing measurable and is omitted. Future work will
derive the interpreted interval without labels, draw a validation cluster that resembles the extrapolation wells, and construct an
untouched well set for a final external estimate.

\appendices

\section{GeoLink Experimental Details}
\label{app:geolink}

\emph{Label audit.} 107 of the 223 GeoLink wells do not overlap any FORCE well; label agreement
on the 116 shared wells is 43.5\% row-wise at identical depths, so the 36-to-12 mapping is
approximate and the labels are noisy (adjacent-row flip rate 11.7\% against 2.9\% in FORCE).
Stratigraphy comes from the NPD stratigraphic-picks release~\cite{npdpicks}.

\emph{Split.} Among the 107 non-overlapping wells, high-carbonate wells are allocated 18/3/3/2 to
train/val/test/ext and chalk-bearing wells guarantee six chalk wells in train; the remaining wells
fill to 71/15/14/5, and within each stratum the spatially farthest wells go to ext. The rule left
the training block without Halite rows while one ext well is 26\% Halite. A confidence surrogate
maps interpretation ambiguity to weights 1.0/0.6/0.3.

\emph{Configuration.} The GeoLink tree model adds $\pm25/\pm50$-row window statistics (mean, std, max, min, and slope of eight curves, left missing where the curve itself is absent) and NPD group and formation codes with depth-to-top, three XGB seeds averaged arithmetically, $\min_{\rm child}w=50$, and validation early stopping. The system retrains both views with the FORCE recipe (gap limit 10, mask, missing token, curve dropout, no attention bias, confidence surrogate as sample weight) and chooses the tree model, $w_v$, and $b$ by GeoLink validation penalty and $T$ by GeoLink validation NLL; the selected values are the GeoLink tree model, $w_{\rm int}=0.6$, $b=1$, and $T=2.6$. Both tree models are built under the gap limit, so no absent curve is filled on either side.

\section{Nine-Metric Table Under the Complete-Row Protocol}
\label{app:nine}
Table~\ref{tab:app9} evaluates every system on one common row set, the rows answered by all ten competitors (all four of their curves present): 146{,}000 of 219{,}898 test rows (66.4\%) and 22{,}050 of 48{,}502 ext rows (45.5\%). $^*$ = one-hot pseudo-probabilities (log loss, ECE, and AUROC are distorted). Best in bold.

Two columns need a reading note. ECE measures only the gap between top-class confidence and argmax accuracy, independently of how accurate a model is. The four-curve competitors are trained with plain cross-entropy on these curves and are honest about being less accurate (XGB on ext: mean confidence $0.699$, accuracy $0.695$), whereas the penalty-soft-label target moves probability mass to adjacent classes, so \method{} is underconfident on these rows (ext: $0.742$ against $0.783$; test: $0.776$ against $0.808$); the temperature, fitted on all validation rows, does not remove this on the complete-curve subset. Log loss, which also rewards discrimination, favors \method{} on both blocks. Segment-length MAE is a per-well average over only six ext wells and is dominated by well 16/11-1~ST3, whose few complete-curve rows form long uniform segments (mean true length 100 rows): CNN and BiLSTM predict a single class there (error $0$), whereas \method{} predicts mean segments of 12.5 rows (error $87.5$, which is $14.6$ of its $23.3$). Without that well its error is $10.5$, against $14.5$ for CNN and $14.6$ for BiLSTM. Boundary F1, the direct measure of boundary placement, is highest for \method{} on both blocks; the competitors place too many boundaries (boundary precision $0.12$--$0.31$ against $0.40$--$0.41$).

\begin{table*}[!t]
\centering
\caption{Complete-row protocol, nine metrics (pen = penalty, mF1 = macro-F1, bAcc = balanced accuracy, ll = log loss, bF1 = boundary F1@$\pm2$, seg = segment-length MAE).}
\label{tab:app9}
\small
\begin{tabular}{l rrrrrrrrr}
\toprule
FORCE test & pen & acc & mF1 & bAcc & ll & ECE & AUC & bF1 & seg \\
\midrule
\method{} & \best{$-$0.495} & \best{.804} & \best{.619} & \best{.637} & \best{.586} & .039 & \best{.949} & \best{.416} & \best{11.7} \\
AdaBoost-T$^*$ & $-$0.632 & .759 & .385 & .380 & 8.693 & .241 & .671 & .329 & 14.2 \\
XGB (4 curves) & $-$0.683 & .745 & .398 & .376 & .801 & .042 & .890 & .305 & 17.6 \\
Random Forest & $-$0.684 & .743 & .397 & .373 & .798 & .051 & .888 & .309 & 18.7 \\
MLP & $-$0.685 & .745 & .392 & .368 & .800 & .043 & .878 & .302 & 16.2 \\
HNFCL$^*$ & $-$0.745 & .733 & .369 & .368 & 9.639 & .267 & .663 & .308 & 16.8 \\
BiLSTM & $-$0.794 & .705 & .331 & .328 & .856 & \best{.018} & .874 & .242 & 31.0 \\
BiGRU & $-$0.796 & .701 & .351 & .348 & .847 & .040 & .878 & .260 & 22.1 \\
CNN & $-$0.798 & .709 & .315 & .307 & .890 & .045 & .857 & .169 & 19.7 \\
ResNet18 & $-$0.983 & .646 & .289 & .291 & 1.494 & .102 & .683 & .199 & 18.2 \\
Naive Bayes & $-$1.038 & .623 & .279 & .280 & 1.184 & .040 & .814 & .335 & 17.5 \\
\midrule
FORCE ext & pen & acc & mF1 & bAcc & ll & ECE & AUC & bF1 & seg \\
\midrule
\method{} & \best{$-$0.455} & \best{.781} & \best{.567} & \best{.557} & \best{.659} & .072 & \best{.943} & \best{.369} & 23.3 \\
MLP & $-$0.631 & .696 & .441 & .453 & .925 & .060 & .920 & .276 & 25.2 \\
AdaBoost-T$^*$ & $-$0.655 & .700 & .333 & .368 & 10.823 & .300 & .665 & .316 & 261.0 \\
XGB (4 curves) & $-$0.672 & .701 & .416 & .440 & .941 & .034 & .916 & .280 & 27.6 \\
CNN & $-$0.734 & .672 & .325 & .350 & .943 & \best{.032} & .860 & .176 & \best{12.1} \\
BiGRU & $-$0.734 & .673 & .305 & .326 & .998 & .038 & .875 & .246 & 25.9 \\
Random Forest & $-$0.736 & .674 & .386 & .400 & .888 & .035 & .928 & .277 & 24.2 \\
HNFCL$^*$ & $-$0.794 & .659 & .346 & .364 & 12.302 & .341 & .660 & .281 & 18.3 \\
BiLSTM & $-$0.797 & .660 & .286 & .303 & 1.062 & .060 & .848 & .229 & 12.2 \\
Naive Bayes & $-$0.827 & .657 & .326 & .332 & 1.068 & .054 & .845 & .305 & 26.0 \\
ResNet18 & $-$1.129 & .546 & .236 & .255 & 1.917 & .155 & .722 & .180 & 30.2 \\
\bottomrule
\end{tabular}
\end{table*}

\section{Reproducibility}
\label{app:repro}
The imputation limit, the interval protocol, and the synthetic-log alternative are switched by the
environment variables \texttt{FORCE2020\_IMPUTE\_MAXGAP}, \texttt{FORCE2020\_PROTOCOL}, and
\texttt{FORCE2020\_IMPUTE}; the backbone options are \texttt{--mask-source post},
\texttt{--mask-mode token}, \texttt{--curve-dropout 0.15}, \texttt{--input-mode abs+rel+ri+mask}
(full-well view) or \texttt{abs+rel+mask} (interval view), \texttt{--no-geap}, and
\texttt{--tta-shifts 0}. The evaluation scripts \texttt{v6\_eval.py} and
\texttt{final\_compare\_2026-11.py} select every weight on validation wells and reproduce
Tables~\ref{tab:main}--\ref{tab:ablview}.

\end{document}